\documentclass[letterpaper]{article} % DO NOT CHANGE THIS
\usepackage[preprint]{aaai2027}  % DO NOT CHANGE THIS
\usepackage[hyphens]{url}  % DO NOT CHANGE THIS
\usepackage{graphicx} % DO NOT CHANGE THIS
\usepackage{natbib}  % DO NOT CHANGE THIS AND DO NOT ADD ANY OPTIONS TO IT  
\usepackage{caption} % DO NOT CHANGE THIS AND DO NOT ADD ANY OPTIONS TO IT
\usepackage{algorithm}
\usepackage{algorithmic}

\usepackage{newfloat}
\usepackage{listings}
\usepackage{amsmath}
\usepackage{amssymb}
\usepackage{bm}
\usepackage{booktabs}
\usepackage{pifont}
\newcommand{\cmark}{\ding{51}}
\newcommand{\xmark}{\ding{55}}
\DeclareCaptionStyle{ruled}{labelfont=normalfont,labelsep=colon,strut=off} % DO NOT CHANGE THIS
\floatstyle{ruled}
\newfloat{listing}{tb}{lst}{}
\floatname{listing}{Listing}
\title{PanoFix: Scaffold-Conditioned Restoration for Poisson-Rendered Panoramas}
\author{
    Yuntian Wang\textsuperscript{\rm 1},
    Chunyu Lin\textsuperscript{\rm 1}\protect\thanks{Corresponding authors.},
    Jiyuan Wang\textsuperscript{\rm 1},
    Zhijie Shen\textsuperscript{\rm 1},
    Jiawei Jiang\textsuperscript{\rm 2},\\
    Jianfeng Xuan\textsuperscript{\rm 1},
    Linyuan Li\textsuperscript{\rm 2},
    Xi Li\textsuperscript{\rm 2},
    Tong Rao\textsuperscript{\rm 2},
    Cihui Pan\textsuperscript{\rm 2}\protect\footnotemark[1]
}
\affiliations{
    \textsuperscript{\rm 1}Beijing Jiaotong University, Beijing, China\\
    \textsuperscript{\rm 2}Realsee, Beijing, China\\
    22281110@bjtu.edu.cn, cylin@bjtu.edu.cn, wangjiyuan@bjtu.edu.cn, zjshen@bjtu.edu.cn,\\
    22281188@bjtu.edu.cn, 26115075@bjtu.edu.cn, lilinyuan001@realsee.com,\\
    lixi042@realsee.com, raotong001@realsee.com, pancihui001@realsee.com
}

\usepackage{bibentry}

\copyrighttext{\vphantom{\copyright}Author's accepted manuscript. Accepted at the Forty-First AAAI Conference on Artificial Intelligence (AAAI-27).}
\begin{document}

\maketitle

\begin{abstract}

Sparse panoramic RGB-D capture enables efficient indoor scene digitization from only a few stations, yet the resulting 3D assets often fail to produce photorealistic novel-view renderings. Existing diffusion-based methods initialize generation from corrupted renderings, creating an inherent trade-off: preserving the rendering retains its artifacts, whereas stronger noising destroys useful target-aligned structure.

We present PanoFix, which generates target panoramas from noise while using degraded renderings as spatial conditions rather than as generative initializations. To resolve the geometric challenges of panoramic scaffold conditioning, we introduce panorama-aware Plücker conditioning to model spherical cross-view geometry and camera relationships, together with a Target-Aligned Cue Adapter (TACA) that injects spatially aligned scaffold information. To support this reconstruction–restoration setting, we construct over 90,000 degraded–reference–target triplets from 9,000 RealSee3D scenes. On 1,000 held-out targets in a controlled evaluation that excludes target RGB, PanoFix improves PSNR over raw Poisson renderings by 4.04 dB on synthetic scenes and 4.52 dB on real scenes, while reducing real-scene LPIPS by 53.3\%. Along fully novel trajectories, PanoFix also improves both Poisson and 3DGS renderings when neither target RGB nor target depth is used for reconstruction. These results show that imperfect reconstructions can serve as effective spatial scaffolds for generative restoration.

\end{abstract}

\section{Introduction}

\begin{figure*}[!t]
    \centering
    \includegraphics[width=.96\textwidth]{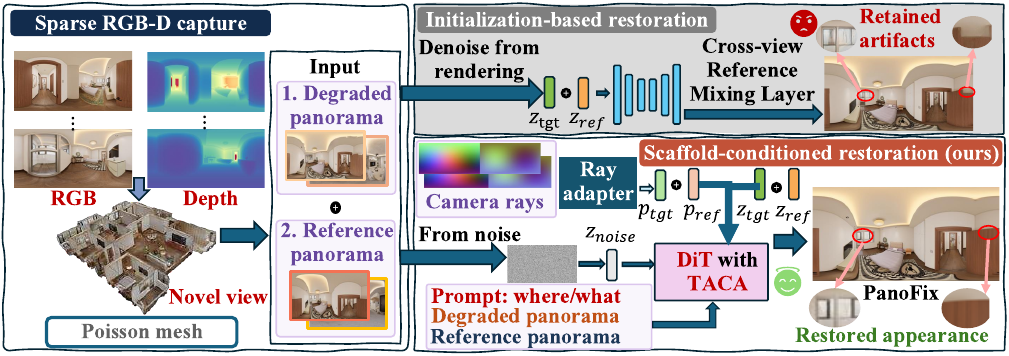}
    \caption{Overview of our pipeline for reconstruction-conditioned panoramic restoration from sparse RGB-D captures.
Left: Our dataset construction as detailed in Sec.~\ref{sec:dataset}.
Right: PanoFix architecture, as described in Sec.~\ref{sec: panofix}.} 
\label{fig:teaser}
\end{figure*}

Sparse panoramic RGB-D capture provides an efficient way to reconstruct indoor scenes. Panoramic RGB-D images captured at a small number of locations can cover most of a room without requiring a densely sampled camera trajectory. However, sparse viewpoints leave many regions poorly observed in geometry or appearance. As a result, novel-view renderings often contain missing textures, texture bleeding, geometry-induced distortions, and other visible artifacts. These artifacts limit photorealistic free-viewpoint rendering from sparse panoramic captures.

Recent advances in generative models have shown promising results in improving renderings produced from imperfect 3D representations~\cite{zhou2023nerflix,wu2025difix3dplus,ryu2025elevating,wei2026gsfix3d,paliwal2025ri3d}. These methods use generative models to refine novel-view renderings produced by NeRF or 3DGS. However, they generally formulate the task as image restoration, treating the reconstruction rendering as a degraded image to be corrected. This formulation does not fully capture the properties of reconstruction renderings. Although their appearance may be unreliable, they still provide target-view geometry, visibility, and occlusion cues derived from the reconstructed scene.

This distinction motivates a different formulation. Instead of using the degraded target-view rendering to initialize the diffusion process, we treat it as a \emph{spatial scaffold} and synthesize the target panorama from noise. The scaffold provides target-aligned cues, while the generative model synthesizes the missing or unreliable appearance. This separates target-view spatial guidance from appearance synthesis.

In sparse panoramic RGB-D capture, metric depth allows the observations to be fused into an explicit surface even when target-view appearance is poorly observed. We therefore adopt a Poisson mesh~\cite{kazhdan2006poisson} as the intermediate scene representation. Unlike 3DGS, which represents a scene using anisotropic, semi-transparent Gaussian primitives rather than an explicit surface, a Poisson mesh provides direct surface geometry for target-view rendering and visibility computation. Its renderings provide useful target-view cues for scene layout, visibility, and object boundaries, even when their appearance is unreliable. The scaffold itself, however, cannot provide complete and reliable scene appearance. We therefore use a nearby captured panorama as a clean source of scene-specific appearance.

A key question is how the Poisson scaffold should be incorporated into the generative model. When the degraded rendering is used to initialize the diffusion process~\cite{meng2022sdedit}, the noise level controls both artifact removal and structure preservation. Low noise retains reconstruction artifacts, whereas high noise removes useful target-aligned cues together with the artifacts. We therefore keep the scaffold separate from the generative state. The target panorama is synthesized from noise, while the unperturbed Poisson rendering is used only as conditioning throughout denoising. This avoids directly propagating its corrupted appearance through the denoising process.

We instantiate this formulation with \textbf{PanoFix}, a scaffold-conditioned generative model that synthesizes photorealistic target panoramas from noise instead of directly restoring the degraded rendering. PanoFix takes a target-view Poisson rendering as the spatial scaffold and a nearby captured panorama as the appearance reference. Panorama-aware Pl\"ucker-ray conditioning encodes the per-token viewing rays and relative camera geometry of the reference and target panoramas. A Target-Aligned Cue Adapter (TACA) selectively injects target-aligned scaffold features into the denoising stream through timestep-aware token gating. Together, these components guide scene-specific appearance generation using the reference panorama while preserving the target-view structure provided by the scaffold.

To train and evaluate PanoFix, we construct paired supervision using fixed Poisson reconstructions. The Poisson geometry is built once, and the target RGB panorama is excluded from both texture baking and all model inputs. This protocol prevents target RGB leakage while preserving the reconstruction artifacts produced by the fixed scene asset. Applied to 9,000 synthetic indoor scenes comprising 274,810 panoramic RGB-D captures, the protocol produces over 90,000 triplets, each consisting of a degraded target-view Poisson rendering, a nearby reference panorama, and the ground-truth target panorama. To our knowledge, this is the first large-scale benchmark for reference-guided panoramic generation from imperfect Poisson reconstructions.

Our contributions are summarized as follows:
\begin{itemize}

\item We formulate post-reconstruction panoramic novel-view synthesis as a \emph{scaffold-conditioned generation} problem. Instead of using degraded Poisson renderings to initialize the diffusion process, we use them as target-view spatial conditioning throughout denoising. This separates structural guidance from appearance synthesis and avoids the noise-level trade-off of initialization-based restoration.

\item We propose \textbf{PanoFix}, a scaffold-conditioned generative framework that synthesizes the target panorama from noise using a Poisson rendering as the spatial scaffold and a nearby captured panorama as the appearance reference. PanoFix introduces panorama-aware Pl\"ucker-ray conditioning for encoding cross-view camera geometry and a Target-Aligned Cue Adapter that injects scaffold features through timestep-aware token gating.

\item We construct the first large-scale dataset for reference-guided panoramic novel-view synthesis from imperfect Poisson reconstructions. It contains over 90,000 degraded--reference--target triplets generated from 9,000 synthetic indoor scenes comprising 274,810 panoramic RGB-D captures.

\end{itemize}

\begin{figure*}[t]
    \centering
    \includegraphics[width=.86\textwidth]{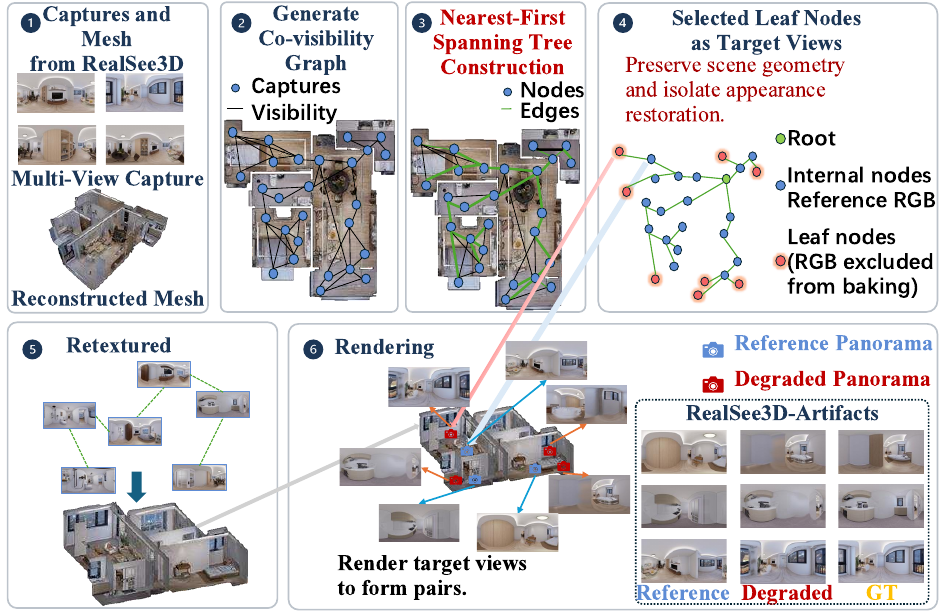}
    \caption{Construction of scaffold--reference--ground-truth triplets from RealSee3D~\cite{Li2025realsee3d_data}.}
    \label{fig:dataset}
\end{figure*}

\begin{table*}[t]
\centering
\small
\begin{tabular}{lcccccc}
\toprule
Dataset
& Scale
& Sparse View
& Indoor
& ERP
& Reference
& 3D Representation
\\
\midrule

DL3DV-Res~\cite{yin2025gsfixer}
& 1,000 train / 137 eval
& \checkmark
& \texttimes
& \texttimes
& \checkmark
& 3DGS
\\

ArtiFixer Data~\cite{delutio2026artifixer}
& DL3DV-based
& \checkmark
& \texttimes
& \texttimes
& \checkmark
& 3DGS
\\

\midrule

RealSee3D~\cite{Li2025realsee3d_data}
& 10,000 scenes
& \checkmark
& \checkmark
& \checkmark
& \texttimes
& RGB-D observations
\\

CM-EVS~\cite{liu2026cm}& 1,275 indoor scenes
& \checkmark
& \checkmark
& \checkmark
& \texttimes
& RGB-D observations
\\

\midrule

\textbf{PanoFix Dataset}
& \textbf{9,000 indoor scenes}& \checkmark
& \checkmark
& \checkmark
& \checkmark
& \textbf{Poisson mesh}
\\

\bottomrule
\end{tabular}
\caption{
Comparison with sparse-view reconstruction and panoramic restoration datasets.
Reference denotes clean cross-view appearance supervision. 
}
\label{tab:dataset_comparison}
\end{table*}

\section{Related Work}
\label{sec:related_work}

\subsection{Sparse Panoramic Reconstruction}

Panoramic capture provides full-sphere observations from a small number of stations, making it an efficient setting for indoor scene digitization. RealSee3D~\cite{Li2025realsee3d_data} provides large-scale panoramic RGB-D data with metric camera poses, while Argus~\cite{li2026argusmetricpanoramic3d} estimates metric poses, depth, and point clouds from sparse, unordered panoramas in a feed-forward manner. Nevertheless, regions observed from only a few camera centers remain under-constrained, leading to incomplete surfaces, occlusion-related errors, and degraded renderings. Our work focuses on restoring such renderings rather than replacing the underlying panoramic reconstruction pipeline.

\subsection{Sparse-View Reconstruction with Geometric Priors}

Sparse-view NeRF and 3DGS methods commonly incorporate depth, normal, or multi-view priors to regularize poorly observed regions~\cite{mildenhall2020nerf,kerbl20233d,xiong2025sparsegs,zhu2024fsgs,chen2024mvsplat,xu2025depthsplat,guedon2024sugar}. Despite these constraints, extreme sparsity can still produce incorrect surfaces, floating primitives, and view-dependent artifacts.

Poisson surface reconstruction~\cite{kazhdan2006poisson} instead estimates a global indicator function from oriented points to produce a continuous, watertight surface. Recent methods primarily optimize the 3D representation for final RGB quality. In contrast, we use the rendered Poisson surface as a target-aligned spatial scaffold and delegate appearance recovery to a downstream generative model.

\subsection{Generative Restoration of Novel-View Renderings}

Generative priors have increasingly been used to repair renderings from imperfect 3D representations. Difix3D+~\cite{wu2025difix3dplus} restores NeRF or 3DGS renderings through diffusion-based denoising from a corrupted initialization. GSFixer~\cite{yin2025gsfixer} and ArtiFixer~\cite{delutio2026artifixer} incorporate video generative priors to improve multi-view consistency, while GSFix3D~\cite{wei2026gsfix3d} and GIFSplat~\cite{chen2026gifsplat} use generative feedback to refine missing regions or underlying 3D Gaussians.

These methods are primarily designed for NeRF or 3DGS renderings and generally use degraded renderings to initialize the denoising trajectory. PanoFix instead treats degraded Poisson renderings as a conditioning signal. This formulation retains its target-aligned spatial evidence without hard-wiring its corrupted pixels into the generative state.

\section{Method}
\subsection{Overview}

As shown in Fig.~\ref{fig:teaser}, given sparse panoramic RGB-D observations with known camera poses, a Poisson mesh \(\mathcal{M}\) is reconstructed from the available panoramic RGB-D captures and thereafter treated as a fixed scene asset. Given a query pose \(T_{\mathrm{tgt}}\), PanoFix synthesizes the target-view RGB appearance conditioned on the degraded rendering \(I_{\mathrm{deg}}=\mathcal{R}(\mathcal{M}, T_{\mathrm{tgt}})\) and a nearby captured panorama \(I_{\mathrm{ref}}\). We next describe the dataset construction protocol used to obtain degraded-reference-target triplets in Sec.~\ref{sec:dataset}, followed by the PanoFix architecture in Sec.~\ref{sec: panofix}.

\subsection{Large-Scale Dataset for Reconstruction Artifact Restoration}
\label{sec:dataset}

To address the lack of datasets for reference-conditioned panoramic restoration under reconstruction-induced appearance artifacts, we build a large-scale dataset based on the synthetic split of RealSee3D~\cite{Li2025realsee3d_data}, spanning 9,000 indoor scenes.

As shown in Fig.~\ref{fig:dataset}, to simulate realistic system-level degradations rather than synthetic image noise, we propose a protocol to generate our dataset:
\begin{enumerate}
    \item \textbf{Reconstruction:} We run the Poisson pipeline on all available views to obtain the 3D mesh.
    \item \textbf{Target RGB exclusion:} We construct a spanning tree over the camera graph and strictly exclude all leaf-node RGB panoramas from texture baking. Each leaf node serves as the target view for training and evaluation.
    \item \textbf{Target rendering:} Rendering this retextured mesh at the target pose yields the degraded panorama $\mathbf{I}_{\mathrm{deg}}$. The parent node of the excluded leaf is used as the clean reference panorama $\mathbf{I}_{\mathrm{ref}}$.
\end{enumerate}

This protocol therefore constitutes a controlled appearance-withholding benchmark on fixed geometry; fully novel viewpoints whose RGB and depth are excluded from reconstruction are evaluated separately in Sec.~\ref{sec:novel-view}.

\subsection{PanoFix: Scaffold-Conditioned Restoration}
\label{sec: panofix}
\subsubsection{Overall Pipeline}

\begin{figure}[!b]
    \centering
    \includegraphics[width=.94\columnwidth]{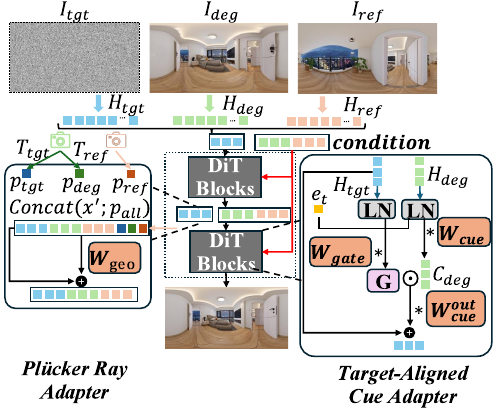}
    \caption{
    Overall architecture of PanoFix. The Pl\"ucker-ray Adapter injects
    camera-aware ray features into the target, degraded, and reference
    streams, while TACA transfers spatially aligned scaffold features from
    the degraded stream to the generated target stream.
    }
    \label{fig:taca_arch}
\end{figure}

Fig.~\ref{fig:taca_arch} illustrates the overall architecture of PanoFix. Given a degraded Poisson rendering $\mathbf{I}_{\mathrm{deg}}$ at the target viewpoint, a clean reference panorama $\mathbf{I}_{\mathrm{ref}}$ from a nearby viewpoint, and their camera poses $\mathbf{T}_{\mathrm{tgt}}$ and $\mathbf{T}_{\mathrm{ref}}$, PanoFix generates a restored target panorama:
\begin{equation}
\hat{\mathbf{I}}_{\mathrm{tgt}}
=
\mathcal{F}_{\theta}
\left(
\mathbf{I}_{\mathrm{deg}},
\mathbf{I}_{\mathrm{ref}},
\mathbf{T}_{\mathrm{tgt}},
\mathbf{T}_{\mathrm{ref}}
\right).
\end{equation}
Here, $\mathbf{I}_{\mathrm{deg}}$ and $\hat{\mathbf{I}}_{\mathrm{tgt}}$ correspond to the same target camera, whereas $\mathbf{I}_{\mathrm{ref}}$ is captured from a different viewpoint. A fixed default text prompt is used for all samples.

PanoFix is fine-tuned from FLUX.2~\cite{flux-2-2025}. The generated target, degraded rendering, and reference panorama are represented as three image-feature sequences: $ \mathbf{H}_{\mathrm{tgt}}, \mathbf{H}_{\mathrm{deg}}, \mathbf{H}_{\mathrm{ref}} $. \\
The target stream is initialized with Gaussian noise through the native FLUX.2 generation process, while the degraded rendering and reference panorama are provided as conditioning inputs. The three feature sequences are concatenated in a fixed order:
\begin{equation}
\mathbf{H}_{\mathrm{all}}
=
\operatorname{Concat}
\left[
\mathbf{H}_{\mathrm{tgt}},
\mathbf{H}_{\mathrm{deg}},
\mathbf{H}_{\mathrm{ref}}
\right].
\end{equation}
For each stream, we construct token-aligned Pl\"ucker-ray features from its camera pose. Since the target stream and degraded rendering correspond to the same target camera, they share the same ray features. The three ray sequences are concatenated using the same ordering as the image features and injected into $\mathbf{H}_{\mathrm{all}}$ before the single-stream transformer blocks, producing the geometry-augmented representation $\widetilde{\mathbf{H}}_{\mathrm{all}}$.

The geometry-augmented features are then jointly processed by the transformer. Its global attention enables information exchange among the target, degraded, and reference streams. Within the transformer, the Target-Aligned Cue Adapter (TACA) additionally transfers spatially aligned features from $\mathbf{H}_{\mathrm{deg}}$ to
$\mathbf{H}_{\mathrm{tgt}}$. The final target features are decoded to generate the restored panorama $\hat{\mathbf{I}}_{\mathrm{tgt}}$.

\subsubsection{Panorama-Aware Pl\"ucker-ray Adapter}
\label{sec:plucker}

Although the multi-image diffusion transformer distinguishes different image streams, its image features do not explicitly encode the camera configuration associated with each panorama. Moreover, standard 2D positional embeddings describe locations on the equirectangular image grid rather than their corresponding spherical viewing directions. We therefore augment the image features with its corresponding world-space Pl\"ucker rays.

For a panoramic image $i$, let $\mathbf{T}_{i}=[\mathbf{R}_{i}\mid\mathbf{t}_{i}]$ denote its camera-to-world pose, where $\mathbf{R}_{i}$ is the camera rotation and $\mathbf{t}_{i}$ is the camera center in world coordinates. An equirectangular pixel coordinate $(u,v)$ is mapped to its unit viewing in camera coordinates:
\begin{equation}
\mathbf{d}^{\mathrm{cam}}(u,v)
=
\Pi_{\mathrm{ERP}}^{-1}(u,v).
\end{equation}
The corresponding world-space ray origin and direction are
\begin{equation}
\mathbf{o}_{i}
=
\mathbf{t}_{i},
\qquad
\mathbf{d}_{i}(u,v)
=
\mathbf{R}_{i}\mathbf{d}^{\mathrm{cam}}(u,v).
\end{equation}
We represent this ray using its Pl\"ucker coordinates $\mathbf{P}_{i}(u,v)$:
\begin{equation}
\mathbf{P}_{i}(u,v)
=
\left[
\mathbf{d}_{i}(u,v);
\mathbf{o}_{i}\times\mathbf{d}_{i}(u,v)
\right]
\in
\mathbb{R}^{6}.
\end{equation}
Evaluating this mapping over the panorama yields a dense ray field $\mathbf{P}_{i}\in\mathbb{R}^{H\times W\times 6}$, which encodes the camera position, orientation, and spherical viewing direction associated with each equirectangular location.

We bilinearly downsample the ray field to the transformer feature resolution and flatten it using the same spatial ordering as the corresponding image features:
\begin{equation}
\mathbf{p}_{i}
=
\mathcal{A}(\mathbf{P}_{i})
=
\operatorname{Flatten}
\left(
\operatorname{Downsample}(\mathbf{P}_{i})
\right).
\end{equation}
Because the generated target and degraded Poisson rendering correspond to the same target camera, they share the same ray features:
\begin{equation}
\mathbf{p}_{\mathrm{tgt}}
=
\mathbf{p}_{\mathrm{deg}}
=
\mathcal{A}(\mathbf{P}_{\mathrm{tgt}}),
\qquad
\mathbf{p}_{\mathrm{ref}}
=
\mathcal{A}(\mathbf{P}_{\mathrm{ref}}).
\end{equation}
Following the ordering of the concatenated image features $\mathbf{H}_{\mathrm{all}}$, we construct the joint ray sequence as
\begin{equation}
\mathbf{p}_{\mathrm{all}}
=
\operatorname{Concat}
\left[
\mathbf{p}_{\mathrm{tgt}},
\mathbf{p}_{\mathrm{deg}},
\mathbf{p}_{\mathrm{ref}}
\right].
\end{equation}

The Pl\"ucker-ray features are injected into
$\mathbf{H}_{\mathrm{all}}$ before the single-stream transformer
blocks through a lightweight residual adapter:
\begin{equation}
\Delta\mathbf{H}_{\mathrm{geo}}
=
W_{\mathrm{geo}}^{\mathrm{out}}
\left(
\operatorname{SiLU}
\left(
W_{\mathrm{geo}}^{\mathrm{in}}
\left[
\mathbf{H}_{\mathrm{all}};
\mathbf{p}_{\mathrm{all}}
\right]
\right)
\right),
\end{equation}
\begin{equation}
\widetilde{\mathbf{H}}_{\mathrm{all}}
=
\mathbf{H}_{\mathrm{all}}
+
\Delta\mathbf{H}_{\mathrm{geo}},
\end{equation}
where $W_{\mathrm{geo}}^{\mathrm{in}}$ and
$W_{\mathrm{geo}}^{\mathrm{out}}$ are learnable projections.
The resulting geometry-aware representation
$\widetilde{\mathbf{H}}_{\mathrm{all}}$ is then processed by the single-stream transformer blocks.
\subsubsection{Target-Aligned Cue Adapter}
\label{sec:taca}
Although Pl\"ucker-ray conditioning provides each image token with explicit camera information, cross-image information exchange still relies on global self-attention. The target stream and degraded Poisson rendering, however, share the same target camera, equirectangular projection, and token grid. Their token-wise correspondence is therefore known by construction, and requiring global attention to recover this correspondence may weaken the transfer of fine-grained target-aligned cues.

To bypass this bottleneck, we introduce the \emph{Target-Aligned Cue Adapter} (TACA) to build a direct, token-wise residual link between the target and degraded features. Let $\mathbf{H}_{\mathrm{tgt}}, \mathbf{H}_{\mathrm{deg}} \in \mathbb{R}^{B \times N \times d}$ represent the target and degraded features at a given transformer layer. We first project the degraded tokens into a lightweight adapter space:
\begin{equation}
\mathbf{C}_{\mathrm{deg}}
=
\operatorname{LN}(\mathbf{H}_{\mathrm{deg}})
W_{\mathrm{cue}} ,
\end{equation}
where $\operatorname{LN}$ denotes Layer Normalization. Since the
degraded rendering contains both useful target-aligned cues and
reconstruction artifacts, TACA adaptively controls the contribution
of its features. Specifically, the gate $\mathbf{G}$ is predicted
from the target features, degraded features, and diffusion timestep:
\begin{equation}
\mathbf{G}
=
\sigma\left(
[
\operatorname{LN}(\mathbf{H}_{\mathrm{tgt}});
\operatorname{LN}(\mathbf{H}_{\mathrm{deg}});
\mathbf{e}_{t}
]
W_{\mathrm{gate}}
\right),
\end{equation}
where $\mathbf{e}_{t}$ is the timestep embedding broadcast along
the token sequence, $\sigma$ denotes the sigmoid function, and
$W_{\mathrm{gate}}$ is a learnable projection. The gated scaffold
cue is then projected back to the target feature space:
\begin{align}
\Delta\mathbf{H}_{\mathrm{tgt}}
&= \bigl(\mathbf{G}\odot\operatorname{SiLU}(\mathbf{C}_{\mathrm{deg}})\bigr)
   W_{\mathrm{cue}}^{\mathrm{out}}, \notag\\
\mathbf{H}_{\mathrm{tgt}}'
&= \mathbf{H}_{\mathrm{tgt}} + \Delta\mathbf{H}_{\mathrm{tgt}},
\end{align}
where $W_{\mathrm{cue}}^{\mathrm{out}}$ is a learnable projection. The updated target features are placed back into the joint feature sequence and processed by the subsequent transformer blocks, while the degraded and reference streams remain unchanged. Rather than copying degraded pixels, TACA transfers learned scaffold features between spatially corresponding tokens, with the timestep-conditioned gate regulating their influence throughout denoising.

\subsubsection{Training}

We train PanoFix using a flow-matching~\cite{lipman2022flow} objective combined with pixel-level and perceptual supervision. At each training step, we encode the ground-truth target panorama as  $\mathbf{z}_0 = \mathcal{E}_{\text{VAE}}(\mathbf{I}_{\text{gt}})$, sample $t \sim \mathcal{U}(0, 1)$ and noise $\boldsymbol{\epsilon} \sim \mathcal{N}(0, \mathbf{I})$, and construct the linear interpolation path:
\begin{equation}
\mathbf{z}_t = (1 - t) \cdot \boldsymbol{\epsilon} + t \cdot \mathbf{z}_0.
\end{equation}
Let $\mathcal{C} = \{\mathbf{I}_{\mathrm{deg}}, \mathbf{I}_{\mathrm{ref}}\}$ denote the conditioning image set. The flow-matching loss regresses the target velocity vector field:
\begin{equation}
\mathcal{L}_{\mathrm{fm}} = \mathbb{E}_{t, \mathbf{z}_0, \boldsymbol{\epsilon}} \left[ \| (\mathbf{z}_0 - \boldsymbol{\epsilon}) - \mathbf{v}_\theta(\mathbf{z}_t, t, \mathcal{C}, \mathbf{p}_{\text{all}}, \mathbf{c}_{\text{text}}) \|_2^2 \right].
\end{equation}

To encourage fine-grained, high-frequency details, we use the predicted velocity to estimate the clean latent and decode it into image space. The estimated clean latent $\hat{\mathbf{z}}_0$ is defined as:
\begin{equation}
\hat{\mathbf{z}}_0 = \mathbf{z}_t + (1-t)\mathbf{v}_\theta(\mathbf{z}_t, t, \mathcal{C}, \mathbf{p}_{\text{all}}, \mathbf{c}_{\text{text}}).
\end{equation}
The reconstructed image is obtained via the VAE decoder $\hat{\mathbf{I}}=\mathcal{D}_{\text{VAE}}(\hat{\mathbf{z}}_0)$. We use LPIPS~\cite{zhang2018perceptual} for perceptual supervision. The overall training loss is formulated as:
\begin{align}
\mathcal{L}_{2} &= \| \hat{\mathbf{I}} - \mathbf{I}_{\text{gt}} \|_2^2, \\
\mathcal{L}_{\mathrm{lpips}} &= \mathrm{LPIPS}(\hat{\mathbf{I}}, \mathbf{I}_{\text{gt}}), \\
\mathcal{L} &= \mathcal{L}_{\mathrm{fm}} + \lambda_{2}\mathcal{L}_{2} + \lambda_{\mathrm{lpips}}\mathcal{L}_{\mathrm{lpips}},
\end{align}
where $\lambda_2$ and $\lambda_{\mathrm{lpips}}$ are balancing hyperparameters. To improve robustness when the reference provides limited evidence or is unavailable, we randomly drop Iref with a probability of 10\% during training. 

\section{Experiments}

To our knowledge, PanoFix is the first method designed to restore panoramas rendered from Poisson reconstructions. Because existing methods differ in reconstruction scaffolds, reference interfaces, and output domains, we first use matched FLUX.2 baselines to evaluate the restoration formulation. We then evaluate fully novel views across Poisson and 3DGS scaffolds and report native 3DGS restoration methods under their supported inference protocols as contextual comparisons.

\subsection{Implementation Details}
\label{sec:implementation}
We use a subset of 34,567 scaffold–reference–ground-truth triplets from 2,000 RealSee3D scenes, 80\% of which are used to train PanoFix. We report results on 500 synthetic targets from the held-out split and 500 targets from a real-world evaluation set, all evaluated in the equirectangular panorama domain. FAED~\cite{buzuti2023frechet} is additionally reported for the synthetic benchmark, using the panorama-specific autoencoder fine-tuned by PanFusion~\cite{zhang2024taming} to measure the distributional similarity between generated and ground-truth panoramas in a panoramic feature space.

We consider two complementary settings. The controlled appearance-withholding benchmark isolates restoration on a fixed reconstructed asset, whereas the trajectory benchmark evaluates fully novel viewpoints whose RGB and depth observations are excluded during reconstruction. All methods operate on the same fixed reconstructed asset, with target RGB withheld from both texture baking and model inputs.

\subsection{Restoration Formulation: Conditioning versus Initialization}

We compare Raw Poisson, Difix-Ref~\cite{wu2025difix3dplus}, matched FLUX.2
Init. and Cond. variants, and PanoFix. All learned baselines are fine-tuned on the same triplets, while the matched FLUX.2 variants differ primarily in whether the degraded rendering initializes the generation process or is supplied as an explicit condition.  For initialization-based variants, we select a
denoising strength of 0.5 on the validation split; the complete
sweep experiment is provided in the supplementary material.

\begin{table}[!htbp]
\centering
\small
\setlength{\tabcolsep}{1mm}
\begin{tabular}{l c c c c c c}
\toprule
Method & Cond. & Init. & PSNR$\uparrow$ & SSIM$\uparrow$
& LPIPS$\downarrow$ & FAED$\downarrow$ \\
\midrule
Raw Poisson
& \xmark & \xmark
& 18.61 & 0.716 & 0.258 & 17.10 \\

Difix-Ref
& \xmark & \cmark
& 20.33 & 0.701 & 0.206 & 4.74 \\

FLUX.2 Init.
& \xmark & \cmark
& 20.35 & 0.755 & 0.259 & 2.80 \\

FLUX.2 Cond.
& \cmark & \xmark
& 21.19 & 0.734 & 0.177 & 2.54 \\

\emph{PanoFix}
& \cmark & \xmark
& \textbf{22.65} & \textbf{0.803}
& \textbf{0.133} & \textbf{2.05} \\
\bottomrule
\end{tabular}%
\caption{
Synthetic ERP results. Cond. and Init. denote whether the
degraded rendering is used as an explicit condition or as the
noised generative state. FLUX.2 variants use matched settings.
}
\label{tab:formulation_synthetic}
\end{table}

\begin{table}[!htbp]
\centering
\small
\setlength{\tabcolsep}{5pt}
\begin{tabular}{l c c c c c}
\toprule
Method & Cond. & Init. & PSNR$\uparrow$
& SSIM$\uparrow$ & LPIPS$\downarrow$ \\
\midrule
Raw Poisson
& \xmark & \xmark
& 15.61 & 0.568 & 0.306 \\

Difix-Ref
& \xmark & \cmark
& 17.59 & 0.630 & 0.259 \\

FLUX.2 Init.
& \xmark & \cmark
& 17.99 & 0.639 & 0.238 \\

FLUX.2 Cond.
& \cmark & \xmark
& 18.33 & 0.668 & 0.205 \\

\emph{PanoFix}
& \cmark & \xmark
& \textbf{20.13} & \textbf{0.690} & \textbf{0.143} \\
\bottomrule
\end{tabular}%
\caption{Real-world ERP results. Cond. and Init. follow the definitions
in Table~\ref{tab:formulation_synthetic}.}
\label{tab:formulation_real}
\end{table}

\begin{figure}[!hbtp]
    \includegraphics[width=.96\columnwidth]{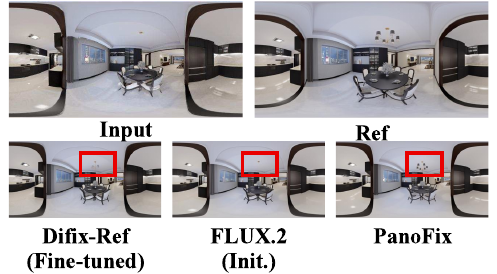}
    \caption{Comparison of conditioning and initialization formulations.}
    \label{fig:viz_init_cond}
\end{figure}

Tables~\ref{tab:formulation_synthetic}
and~\ref{tab:formulation_real} show that PanoFix performs
best on both datasets. Relative to Raw Poisson, it improves
PSNR by 4.04 dB on synthetic targets and 4.52 dB on real
targets, while reducing LPIPS from 0.258 to 0.133 and from
0.306 to 0.143, respectively. Cond. also achieves
substantially lower LPIPS than Init., supporting the use
of the degraded rendering as conditioning evidence rather
than as the generative initialization. Fig.~\ref{fig:viz_init_cond}
provides qualitative comparisons.

\subsection{Ablation of TACA and Ray Geometry}
We analyze the two components responsible for injecting target-aligned spatial evidence into PanoFix. Pl\"ucker-ray conditioning explicitly encodes the spherical camera geometry and cross-view relationship between the reference and target panoramas, whereas TACA adaptively injects local cues from the degraded target-aligned scaffold throughout denoising. We ablate the two components while keeping the target scaffold, reference panorama, FLUX.2 backbone, and training setup fixed. The variant without either component corresponds to the matched FLUX.2 Cond. baseline.

\begin{table}[!hbtp]
\centering
\small
\begin{tabular}{c c c c c c}
\toprule
Domain & Pl\"ucker & TACA & PSNR$\uparrow$ & SSIM$\uparrow$ & LPIPS$\downarrow$ \\
\midrule
Synthetic & \xmark & \xmark & 21.19 & 0.734 & 0.177 \\
Synthetic & \cmark & \xmark & 21.38 & 0.753 & 0.151 \\
Synthetic & \xmark & \cmark & 22.35 & 0.792 & 0.148 \\
Synthetic & \cmark & \cmark & \textbf{22.65} & \textbf{0.803} & \textbf{0.133} \\
\midrule
Real & \xmark & \xmark & 18.33 & 0.668 & 0.205 \\
Real & \cmark & \xmark & 18.51 & 0.680 & 0.199 \\
Real & \xmark & \cmark & 19.33 & 0.686 & 0.151 \\
Real & \cmark & \cmark & \textbf{20.13} & \textbf{0.690} & \textbf{0.143} \\
\bottomrule
\end{tabular}
\caption{Ablation of TACA and Pl\"ucker-ray conditioning.}
\label{tab:ablation}
\end{table}

\begin{table*}[!hbpt]
\centering
\begin{tabular}{l c c c c c c}
\hline
Method
& ERP PSNR$\uparrow$
& ERP SSIM$\uparrow$
& ERP LPIPS$\downarrow$
& Pin. PSNR$\uparrow$
& Pin. SSIM$\uparrow$
& Pin. LPIPS$\downarrow$ \\
\hline
Raw 3DGS
& 22.32 & 0.778 & 0.224
& 22.28 & 0.817 & 0.252 \\
PanoFix (3DGS)
& 23.30 & 0.821 & 0.134
& 22.59 & 0.831 & 0.173 \\
Raw Poisson
& 23.62 & 0.860 & 0.120
& 23.02 & 0.857 & 0.162 \\
PanoFix (Poisson)
& 26.11 & 0.881 & 0.084
& 25.12 & 0.866 & 0.128 \\
\hline
\end{tabular}
\caption{
Fully novel-view evaluation across reconstruction scaffolds
and projection domains on 50 RealSee3D scenes.
}
\label{tab:cross_scaffold}
\end{table*}

Tab.~\ref{tab:ablation} shows that both components consistently improve performance. TACA provides the larger individual gain, increasing PSNR by 1.16 dB on the synthetic benchmark and 1.00 dB on the real-world benchmark. Pl\"ucker-ray conditioning yields smaller independent improvements but complements TACA, particularly on real scenes, where the complete model gains a further 0.80 dB over TACA alone.

\begin{figure}[hbtp]
    \centering
    \includegraphics[width=0.9\columnwidth]{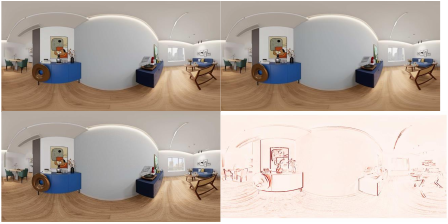}
    \caption{Qualitative effect of TACA. From top left to bottom right: w/o TACA, w/ TACA, GT, and the per-pixel error reduction obtained by TACA. Darker red indicates a larger reduction.}
    \label{fig:cue}
\end{figure}

Fig.~\ref{fig:cue} further shows that TACA mainly improves edges and structural boundaries. Reference ablations are provided in the supplementary material.

\subsection{Cross-Scaffold Evaluation on Fully Novel Views}
\label{sec:novel-view}
We evaluate the 79 intermediate poses of 81-pose trajectories
from 50 scenes, totaling 3,950 fully novel views. Both
scaffolds are reconstructed from the same sparse RGB-D
observations, and perspective metrics use matched
reprojections of the panoramic outputs.

Table~\ref{tab:cross_scaffold} shows consistent gains across
scaffolds and projections. PanoFix improves both Poisson and 3DGS
renderings without additional 3DGS-specific fine-tuning, with its native
Poisson scaffold performing best overall.

\begin{figure}[!hbtp]
\centering
\includegraphics[width=\columnwidth]{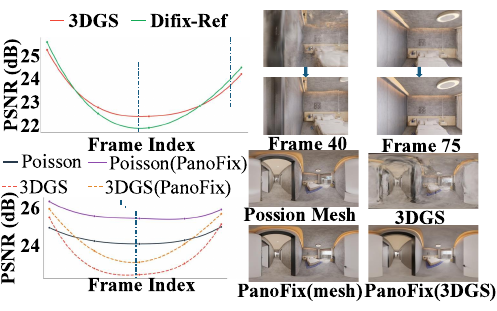}
\caption{Trajectory-wise comparison across scaffolds and restoration methods. Top: PSNR curves and selected results for raw 3DGS and Difix-Ref. Bottom: PSNR before and after PanoFix on mesh and 3DGS, with corresponding inputs and restored outputs at the highlighted frame.}
\label{fig:trajectory_comparison}
\end{figure}

Figure~\ref{fig:trajectory_comparison} further shows that the per-frame improvements persist along the illustrated trajectory rather than being limited to isolated target views.

\begin{table}[t]
\small
\centering
\begin{tabular}{l c c c}
\hline
Method & PSNR$\uparrow$ & SSIM$\uparrow$ & LPIPS$\downarrow$ \\
\hline
Raw 3DGS & 22.28 & 0.817 & 0.252 \\
GSFixer & 21.54 & 0.821 & 0.175 \\
Difix-Ref (pretrained) & 22.15 & 0.811 & 0.173 \\
PanoFix (3DGS) & 22.59 & 0.831 & 0.173 \\
ArtiFixer & 23.60 & 0.853 & 0.144 \\
Raw Poisson & 23.02 & 0.857 & 0.162 \\
PanoFix (Poisson) & 25.12 & 0.866 & 0.128 \\
\hline
\end{tabular}
\caption{
Contextual comparison with native 3DGS restoration methods on fully novel perspective views.
}
\label{tab:3dgs_transfer}
\end{table}

Because prior methods use different inputs and inference protocols,
Table~\ref{tab:3dgs_transfer} serves as a contextual comparison.
PanoFix improves raw 3DGS without 3DGS-specific fine-tuning and performs best with its native Poisson scaffold.

\begin{figure}[!ht]
    \centering
    \includegraphics[width=\columnwidth]{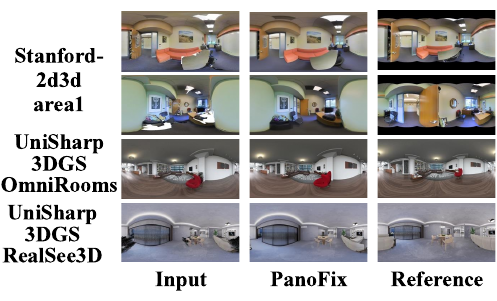}
    \caption{
    Qualitative out-of-domain transfer to Stanford2D3D mesh
    and UniSHARP 3DGS renderings without additional fine-tuning.
    }
    \label{fig:general}
\end{figure}

Without additional fine-tuning, we further apply PanoFix to
Stanford2D3D mesh renderings~\cite{armeni2017joint} and
UniSHARP feed-forward 3DGS renderings~\cite{song2026unisharp}.
The results are shown in Fig.~\ref{fig:general}.

\section{Conclusion}

We presented PanoFix for post-reconstruction panoramic novel-view restoration from sparse RGB-D captures. PanoFix generates target views from noise, using degraded Poisson renderings as target-aligned conditions, a nearby panorama for appearance, and Pl\"ucker rays for cross-view geometry. Experiments and ablations validate the proposed formulation and components across panoramic, perspective, and 3DGS settings, with the strongest performance obtained using the Poisson scaffold. These results show that imperfect reconstruction renderings can provide effective spatial guidance without forcing generation to preserve their corrupted appearance.

\section*{Acknowledgments}
This work was supported by the National Natural Science Foundation of China (NSFC) under Grant (62573039,U2441242).

\bibliography{CameraReady5538/aaai2027}

\end{document}